\pdfoutput=1
\documentclass[letterpaper]{article}
\usepackage[preprint]{aaai2027}
\usepackage[hyphens]{url}
\usepackage{graphicx}
\usepackage{caption}
\usepackage{booktabs}
\usepackage{multirow}
\usepackage{amsmath}
\usepackage{amssymb}
\usepackage{xspace}
\usepackage{natbib}
\newcommand{\method}{CroTab\xspace}
\newcommand{\bd}[1]{\textbf{#1}}
\newcommand{\sd}[1]{\underline{#1}}
\newcommand{\sdv}[1]{\,{\scriptsize #1}}

\title{CroTab: Cross-Rendering Self-Distillation for Robust Table Reasoning}
\author{
    Shenghao Ye\textsuperscript{\rm 1}\equalcontrib,
    Wang Luo\textsuperscript{\rm 2}\equalcontrib,
    Yue Yu\textsuperscript{\rm 3}\equalcontrib,
    Yu Guo\textsuperscript{\rm 1},
    Shuangwu Chen\textsuperscript{\rm 1}\corresponding,
    Xiaobin Tan\textsuperscript{\rm 1},
    Jian Yang\textsuperscript{\rm 1}
}
\affiliations{
    \textsuperscript{\rm 1}University of Science and Technology of China\\
    \textsuperscript{\rm 2}Sun Yat-sen University 
    \textsuperscript{\rm 3}Wuhan University\\
    ssh0321y@mail.ustc.edu.cn
}

\begin{document}
\maketitle

\begin{abstract}
Table reasoning is a core capability of large language models. Tables in real-world applications come from many
sources, so the same table can take many surface forms: it can be serialized in different ways, and its rows and
columns reordered without changing its content. We refer to these surface forms as \emph{table renderings}.
However, prior studies find that models perform differently across renderings of the same table. Our
systematic analysis reveals three observations: models exhibit clear performance gaps across renderings;
these gaps stem from severe cross-rendering inconsistency, as a model is neither consistently correct nor
consistently incorrect across renderings of one table; and their potential ceilings lie far above their
actual performance. We further find that these capabilities are complementary, since samples answered
incorrectly under one rendering are often answered correctly under another. This leads to our idea of
letting the model learn from itself across renderings. We propose \method, a cross-rendering
self-distillation framework that dynamically selects teachers for each sample, aligns only the answer and
the evidence on the original table, and leaves the reasoning free. Averaged over four benchmarks, \method improves accuracy by $2.0$ to $4.7$ points and reduces answer
inconsistency by $3.6$ to $5.0$ points over the strongest baseline on every backbone.
\end{abstract}


\section{Introduction}
Table reasoning has become a fundamental capability of large language models (LLMs) in real-world
applications, including data analysis~\citep{tqabench2024}, financial
decision-making~\citep{zhao2024docmath}, and scientific research~\citep{newman2024arxivdigestables}.
Unlike free-form text, tables organize information in a two-dimensional row-column structure and must
therefore be serialized into a one-dimensional token sequence before being processed by text-based LLMs.
However, table serialization is not unique. The same table can be represented in different formats, such
as Markdown, HTML, JSON, or LaTeX. Moreover, when row or column order carries no additional semantics,
rows and columns can be reordered without changing the underlying table content. As a result, the same
table can appear in many different surface forms, all of which we collectively refer to as \emph{table
renderings}.

Prior studies find that table rendering significantly affects how models reason over tables, even when the
question and the table content remain the same~\citep{tabverse2026,sui2024table,liu2024rethinking}.
Specifically, for the same question, models may produce different or even contradictory answers when the
same table is rendered differently. This
suggests that models struggle to maintain stable and reliable table reasoning in cross-rendering
settings.

To investigate this phenomenon, we conduct a series of empirical studies, as detailed in
Sec.~\ref{sec:study}. We evaluate several advanced LLMs on multiple standard table reasoning benchmarks,
varying only the table rendering while keeping the question and table content unchanged. Our analyses
reveal three key observations: (1) advanced LLMs exhibit clear performance gaps across table
renderings; (2) these gaps stem from severe cross-rendering inconsistency, as models fail to
produce consistent answers across renderings of the same table; and (3) advanced LLMs have high
potential performance ceilings, but this inconsistency keeps their actual performance far below these
ceilings. These observations motivate the central research question of this work: how can we reduce
cross-rendering inconsistency to improve overall performance and narrow the performance gaps?

To explore a potential solution, we uncover an intriguing pattern: the model exhibits complementary
capabilities across renderings. Samples it answers incorrectly under one rendering can be answered
correctly under another. This suggests a natural idea: can the model learn from itself across renderings by
transferring successful reasoning from the renderings where it succeeds to those where it fails? Such
cross-rendering transfer could improve overall performance and narrow the performance gaps across
renderings.

\begin{figure*}[t]
\centering
\includegraphics[height=0.224\textwidth]{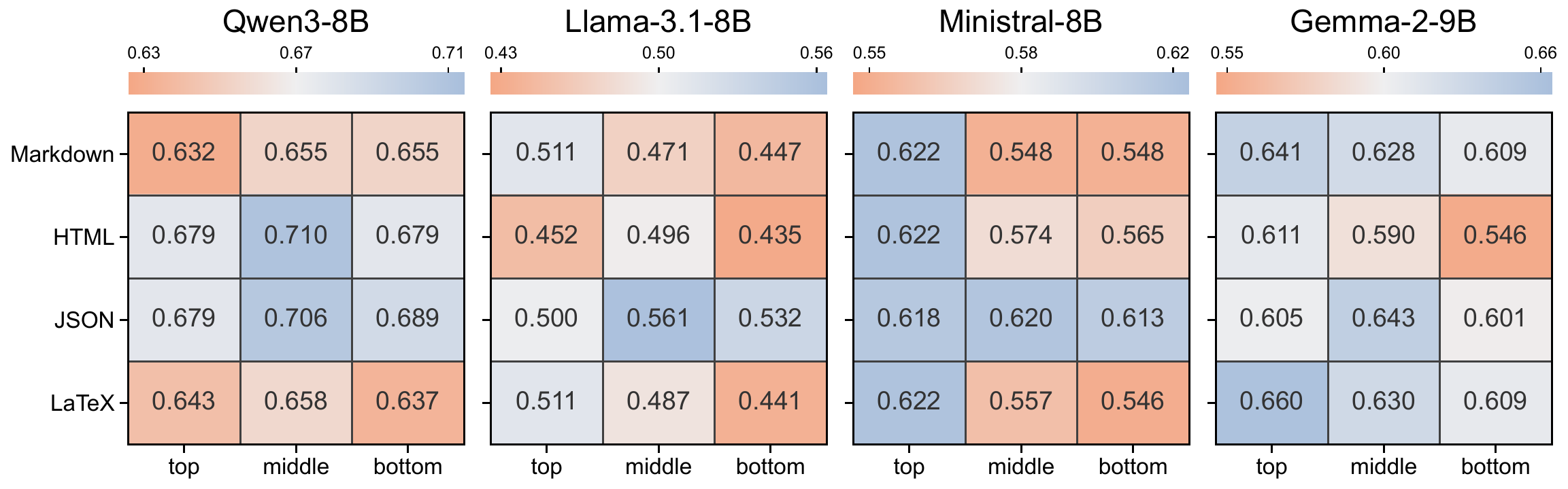}%
\hspace{0.008\textwidth}%
\includegraphics[height=0.224\textwidth]{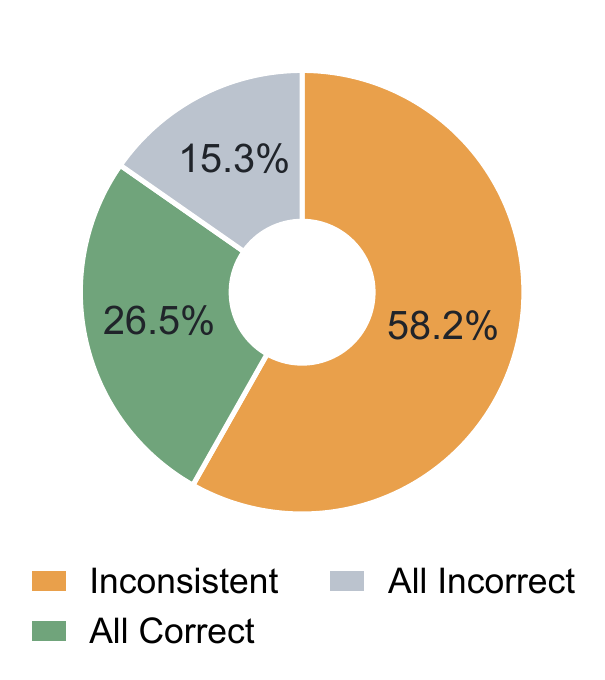}
\caption{(Left) Accuracy of each model under the twelve renderings of HiTab, normalized within
each panel. (Right) Share of all-correct, inconsistent and all-incorrect samples on HiTab, averaged over the
four models.}
\label{fig:effect}
\end{figure*}

Such cross-rendering transfer can be naturally formulated as self-distillation, where the model learns
from its own successful outputs. However, applying self-distillation across renderings poses two key
challenges. First, reasoning traces depend on rendering-specific formats and row-column positions, making
them unsuitable for direct transfer. This requires constructing a transferable distillation target. Second,
the renderings under which the model succeeds vary across samples. No fixed rendering can therefore
consistently serve as the teacher, requiring a reliable teacher to be selected dynamically for each sample
during training. Both challenges have to be addressed within a single framework.

To address these challenges, we propose \method, a \underline{cro}ss-rendering self-distillation framework for
\underline{tab}le reasoning. A rendering changes how a table is laid out, so it changes the reasoning path, but
it does not change the answer or the evidence the answer rests on. \method therefore aligns only the answer and
the evidence across renderings, and leaves the reasoning free. For each sample, \method keeps the renderings the
model already answers correctly as teachers, and merges their answers and evidence into a single target on the
original table. \method then trains the model to reach this target under every rendering, while every rendering keeps a
reasoning path of its own, so that the model answers the question reliably under whichever rendering it reads.

\textbf{Our Contributions.}
\underline{(1) \textit{New Perspective.}} We systematically study how table rendering affects LLM
reasoning and analyze the cause. The gap comes from cross-rendering inconsistency, and the
capability is present but expressed only under certain renderings.
\underline{(2) \textit{Novel Framework.}} We propose \method, a cross-rendering self-distillation framework for table reasoning.
Through knowledge decomposition and dynamic teacher selection, \method distills the ability shown under
favorable renderings into the unfavorable ones, thereby improving robustness.
\underline{(3) \textit{SOTA Performance.}} Experiments on four backbones and four benchmarks show that \method improves accuracy and
cross-rendering consistency together, by $2.0$ to $4.7$ and $3.6$ to $5.0$ points over the strongest
baseline.

\section{Preliminary}\label{sec:prelim}
\paragraph{Table Rendering.} A table $T$ has a header $H=(c_1,\dots,c_M)$ and rows $R=(r_1,\dots,r_N)$.
Since a language model reads only one-dimensional token sequences, a \emph{rendering function} $\rho$
serializes $T$ into a text sequence $x=\rho(T)$, which we call a \emph{rendering}. A rendering varies along
two axes: the \emph{format} $f\in\mathcal{F}=\{$Markdown, HTML, JSON, LaTeX$\}$, which decides how the table
is written, and the \emph{position} $\pi\in\Pi=\{$top, middle, bottom$\}$, which decides where the row
holding the answer sits once the rows are reordered. Neither changes the table content, the question, or the
gold answer. Pairing every format with every position gives a controlled family of twelve renderings
$\{x_{f,\pi}=\rho_{f,\pi}(T)\}_{f\in\mathcal{F},\pi\in\Pi}$ per table, so any difference in model behavior
can be attributed to the rendering alone.

\paragraph{Table Reasoning with LLMs.} Given a rendering $x=\rho_{f,\pi}(T)$ and a natural language
question $q$, a large language model $p_\theta$ reasons over $x$ and produces an answer $\hat{y}$, which is
evaluated against the gold answer $y$. Since the prediction is made from the rendering rather than from the
table itself, an ideal reasoner should return the same correct answer no matter which rendering of $T$ it
happens to read.

\section{Motivation}\label{sec:study}
We begin by revisiting several advanced LLMs and evaluating their effectiveness on table reasoning tasks.
To this end, we conduct a pilot study guided by the following question.

\noindent\textbf{RQ1 --} \emph{Does rendering alone change how LLMs reason?}

\paragraph{Effectiveness Analysis.} We evaluate four widely used LLMs, Qwen3-8B~\citep{qwen3},
Llama-3.1-8B-Instruct~\citep{grattafiori2024llama3}, Ministral-8B-Instruct~\citep{mistral2024ministraux} and
Gemma-2-9B-it~\citep{gemmateam2024gemma2}, on two benchmarks, HiTab~\citep{cheng2022hitab} and
Open-WikiTable~\citep{kweon2023open}. For the table in each sample, we build the twelve renderings of
Sec.~\ref{sec:prelim}, which preserve its semantics, and every accuracy is averaged over three independent
inference runs. As shown in Fig.~\ref{fig:effect} (left), all four models show substantial accuracy gaps
across renderings on HiTab, ranging from $7.6$ to $12.6$ points. Open-WikiTable shows the same pattern.
\newline
\textbf{Observation 1.} Existing advanced LLMs exhibit clear performance gaps across table renderings, even
when the question and the table content both remain unchanged.

\paragraph{Gap Analysis.}
To identify the source of these gaps, we classify each sample as all-correct, all-incorrect, or
inconsistent, depending on whether the model answers correctly under all, none, or only some renderings.
As shown in Fig.~\ref{fig:effect} (right), inconsistent samples account for $58.2\%$ on average across the
four models. In other words, for most samples, the model is neither consistently correct nor consistently
incorrect across renderings, even though all twelve renderings share the same question and the same table
content.
\newline
\textbf{Observation 2.} The gaps stem from severe cross-rendering inconsistency, as models fail to produce
stable and consistent answers across renderings of the same table.

\begin{figure}[t]
\centering
\includegraphics[width=0.495\columnwidth]{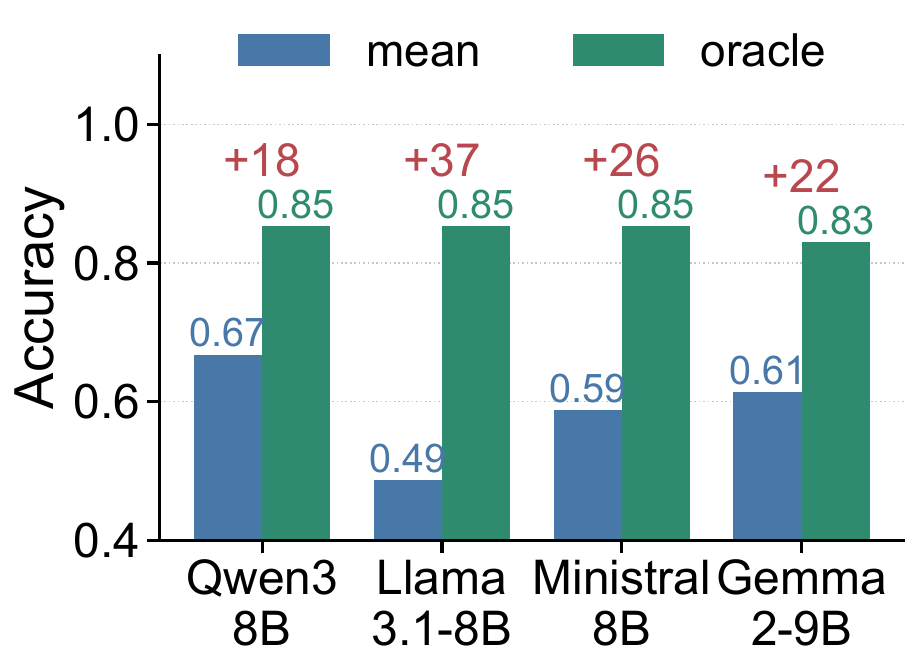}\hfill
\includegraphics[width=0.495\columnwidth]{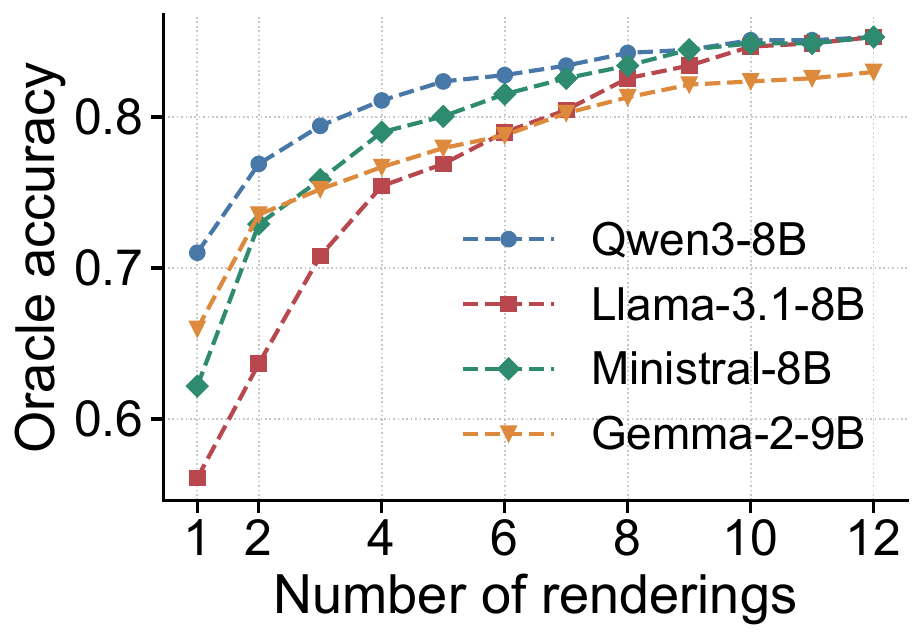}
\caption{(Left) Mean accuracy across the twelve renderings and oracle accuracy. (Right) Change in
oracle accuracy as the number of considered renderings increases.}
\label{fig:diag}
\end{figure}

\paragraph{Further Analysis.}
We further analyze this inconsistency. For each sample, we define renderings yielding correct and incorrect
answers as \emph{favorable} and \emph{unfavorable renderings}, respectively. We then define oracle accuracy
as the proportion of samples answered correctly under at least one rendering, using it to estimate the
model's potential performance ceiling. As shown in Fig.~\ref{fig:diag} (left), oracle accuracy is high
across all models and substantially exceeds the corresponding mean accuracy, indicating that the actual
performance of every model remains far below its potential ceiling.
\newline
\textbf{Observation 3.} Advanced LLMs have high potential performance ceilings, but cross-rendering
inconsistency keeps their actual performance far below this potential.

\medskip\noindent These observations motivate a subsequent research question.
\newline
\textbf{RQ2 --} \emph{So how can we reduce cross-rendering inconsistency, in order to narrow the
performance gaps and better realize the potential that these models already have?}

\paragraph{Key Idea.}
The trend in Fig.~\ref{fig:diag} (right) suggests a natural idea. Oracle accuracy continues to increase as
the number of considered renderings grows, indicating that different renderings are better suited to
different samples and thus offer complementary strengths. This naturally raises the question: since the
model succeeds under favorable renderings but fails under unfavorable ones for most samples, can the
reasoning that succeeds in the former be transferred to the latter?

\begin{figure}[t]
\centering
\includegraphics[width=0.495\columnwidth]{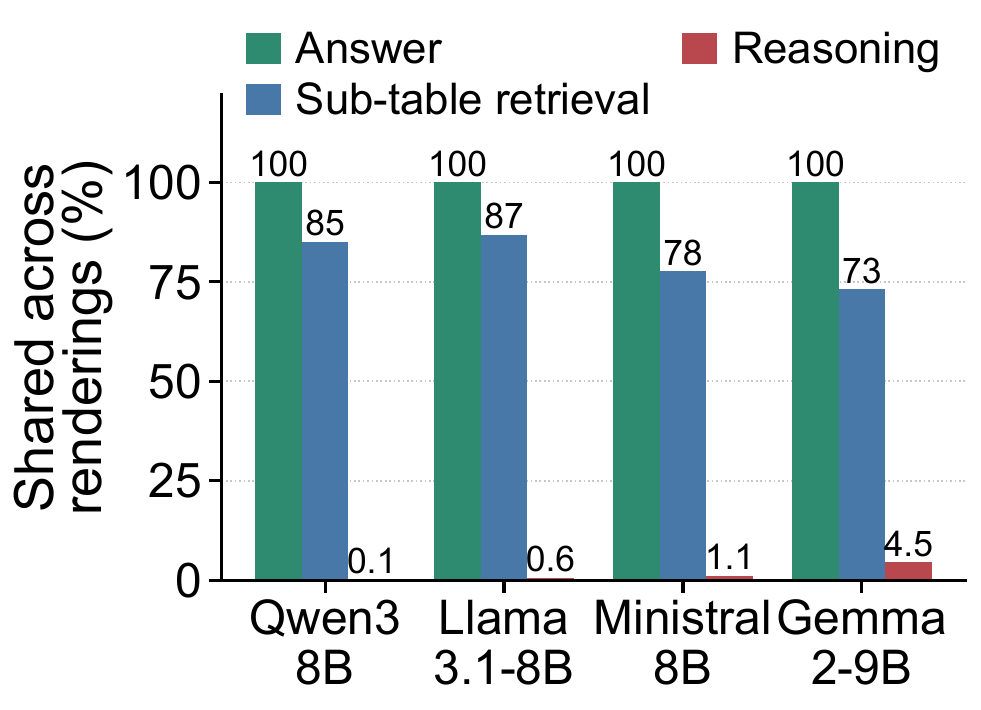}\hfill
\includegraphics[width=0.495\columnwidth]{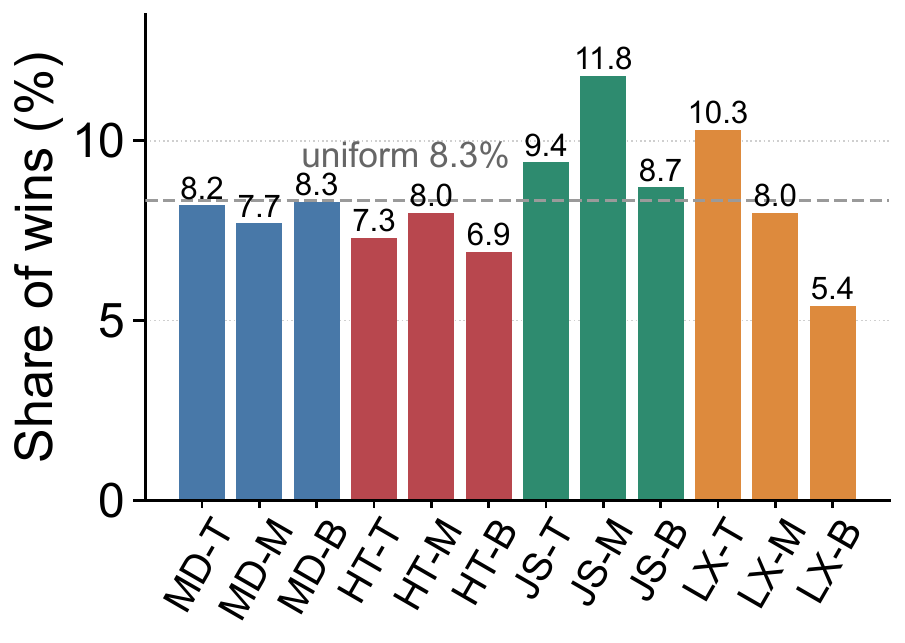}
\caption{(Left) Cross-rendering consistency of the three response components. (Right) Distribution
of favorable renderings among samples answered correctly.}
\label{fig:dynamic}
\end{figure}

\paragraph{Challenges of Self-Distillation.}
Self-distillation provides a natural way to realize this transfer. The model itself serves as the teacher,
since correct responses already exist among its outputs under favorable renderings, without requiring an
external teacher model. However, applying self-distillation across renderings remains challenging.
\textbf{(1)~How should the distillation target be constructed?} Reasoning generated under one rendering
cannot be directly transferred to another because renderings differ in format and layout. We decompose each
correct response into three components: the reasoning trace, subtable retrieval, and final answer, and
analyze their consistency across renderings. As shown in Fig.~\ref{fig:dynamic} (left), the final answer is
shared by construction, and $73\%$--$87\%$ of response pairs identify the same evidence cells. In contrast,
at most $4.5\%$ follow the same reasoning trace, since such traces often rely on rendering-specific
positions. Thus, constructing a target that preserves transferable evidence and answers while adapting the
reasoning trace remains challenging. \textbf{(2)~How should the teacher be selected?} Favorable renderings
vary across samples, so no fixed rendering can consistently serve as the teacher. As shown in
Fig.~\ref{fig:dynamic} (right), favorable renderings are distributed across all twelve renderings, with
each accounting for $5.4\%$--$11.8\%$, compared with a uniform share of $8.3\%$. A reliable teacher must
therefore be selected dynamically for each sample during training.

\paragraph{Motivation for \method.} Our analyses above highlight the need for a self-distillation
framework for table reasoning in the cross-rendering setting, one that must decide how to construct the
distillation target and how to select, for each sample, a reliable teacher among its favorable renderings.

\begin{figure*}[t]
\centering
\includegraphics[width=0.96\textwidth]{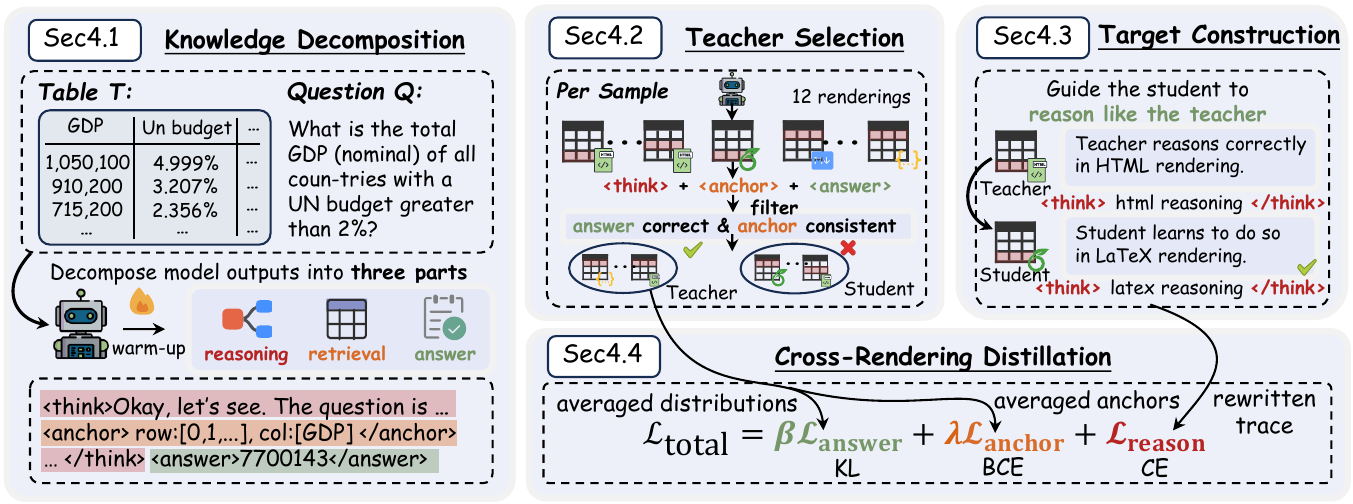}
\caption{Overview of \method. A response is decomposed into a reasoning trace, an anchor and an answer.
The renderings a sample answers correctly supply the target for its answer and anchor, while each rendering
keeps its own trace.}
\label{fig:method}
\end{figure*}

\section{\method}\label{sec:method}
Motivated by this analysis, we propose \method, a cross-rendering self-distillation framework designed for
table reasoning that improves a model's robustness to how its input table is rendered. \method runs in four
stages. It first splits the knowledge behind a response into a part that survives a change of rendering and
a part that does not (Sec.~\ref{sec:decomp}). It then lets every sample keep the renderings it answers correctly as
teachers (Sec.~\ref{sec:teacher}). It next turns those teachers into one target for each part
(Sec.~\ref{sec:target}). It finally trains the model to reach those targets under all twelve
renderings (Sec.~\ref{sec:cons}).

\subsection{Knowledge Decomposition}\label{sec:decomp}
Renderings move the cells of a table without changing them. A response that is correct under one rendering is
therefore only partly reusable under another. The answer still holds, and the cells behind it are still the
same cells of $T$, but the reasoning path does not hold, because it walks the layout the model was given. A
plain response hides this split. It puts a free-form trace inside \texttt{<think>} and a prediction inside
\texttt{<answer>}, and the trace never states which cells it used, so the reusable part cannot be told apart
from the rest and nothing can be safely carried to another rendering.

We therefore ask the model to name the cells that its reasoning relies on. Under a rendering $x_k$ it emits
\begin{equation}\label{eq:decomp}
o_k=(c_k,\,g_k,\,\hat{y}_k),
\end{equation}
where $c_k$ is the reasoning path, $g_k$ lists the rows and columns the reasoning uses, as they appear in
$x_k$, and $\hat{y}_k$ is the answer. We call $g_k$ a \emph{table anchor}, written inside \texttt{<think>}
between \texttt{<anchor>} and \texttt{</anchor>}. The model already writes a trace, so this refines it rather
than adding an output channel, and the \texttt{<answer>} a user reads is unchanged.

Written this way, a correct response states its own transfer behavior. Anchors from different renderings are
only comparable in a shared frame, so before rendering we attach a stable identifier to every row and column
of $T$, write $\Omega(T)$ for the identifier set, and let $\mu_k$ send a visible coordinate of $x_k$ back to
its identifier. A rendering only permutes and reformats, so $\mu_k$ is a bijection and $\mu_k^{-1}$ is well
defined. For every rendering answered correctly,
\begin{equation}\label{eq:inv}
\hat{y}_k=y,\qquad \mu_k(g_k)=a,\qquad c_k=c(x_k,q),
\end{equation}
where $y$ is the gold answer and $a\subseteq\Omega(T)$ is the rendering-independent evidence set. The answer is invariant, the anchor is invariant once its
coordinates are translated, and only the reasoning path depends on the rendering. Two of the three fields
therefore transfer, which is what lets a rendering the model answers correctly teach one that it does not.

\paragraph{Format Warm-Up.}
The base model does not follow this protocol on its own, and a missing tag or a bad anchor would make the next
stage unreliable. We therefore prompt it on a subset of the training data, keep the responses
that match the gold answer and carry a valid anchor, and run a short SFT on this seed set
$\mathcal{D}_{\mathrm{seed}}$, giving the warm-up model $p_{\theta_0}$. It sees one rendering per sample and
performs no cross-rendering distillation, so it fixes the output format and nothing else.

\subsection{Dynamic Teacher Selection}\label{sec:teacher}
Sec.~\ref{sec:study} shows that favorable renderings move from sample to sample. A fixed teacher, such as
always distilling from Markdown with the evidence on top, would therefore be poor on most samples. Every sample
picks its own instead. We freeze the warm-up model $p_{\theta_0}$, let it answer all
$K=12$ renderings $\mathcal{X}(T)=\{x_k\}_{k=1}^{K}$ of the sample, and split them by correctness into
$\mathcal{K}^{+}=\{k\mid\operatorname{Match}(\hat{y}_k,y)=1\}$ and its complement $\mathcal{K}^{-}$, where
$\operatorname{Match}$ is the dataset answer matcher. The renderings in $\mathcal{K}^{+}$ are the
favorable ones for this sample and supply its teachers, while those in $\mathcal{K}^{-}$ are the ones that
need a target. A sample with $\mathcal{K}^{+}=\emptyset$ is dropped.

A correct answer alone is not enough to make a good teacher. A rendering can reach the right answer while
naming the wrong cells, and such an anchor would poison the shared target. We therefore keep a teacher only
if its anchor is well formed and agrees with at least one other teacher,
\begin{equation}\label{eq:retain}
\begin{aligned}
\mathcal{S}^{+}=\big\{k\in\mathcal{K}^{+}\ \big|\ & a_k\neq\emptyset,\ \ a_k\subseteq\Omega(T),\\
& \textstyle\max_{j\neq k}\,|a_k\cap a_j|>0\big\},
\end{aligned}
\end{equation}
where $a_k=\mu_k(g_k)$ is the anchor of teacher $k$ read in canonical identifiers. Without evidence labels,
agreement among independent anchors is the only signal of correctness, so an anchor overlapping with none of
the others is discarded.

\subsection{Target Construction}\label{sec:target}
Each part of a response transfers differently, so each needs its own target. We build all three from
$\mathcal{S}^{+}$, using the gold answer only to check correctness and normalize it.

\textbf{Answer Target.} The answer is invariant, so every teacher speaks about the same quantity and all of
them can vote. What the teachers add is not the answer itself, which the gold label already gives, but the
distribution over it. We record the teacher distribution $\mathbf{z}_k$ on the answer span by teacher forcing
the normalized answer $y$, which makes the distributions comparable position by position. Averaging them over the retained teachers
gives the shared answer target,
\begin{equation}\label{eq:ybar}
\bar{\mathbf{y}}=\frac{1}{|\mathcal{S}^{+}|}\sum_{k\in\mathcal{S}^{+}}\mathbf{z}_k,
\end{equation}
where $\bar{\mathbf{y}}$ is the shared answer target. Averaging preserves the agreement among teachers and
softens the positions where they disagree, which a one-hot gold label would throw away.

\textbf{Anchor Target.} The evidence is invariant only after its coordinates are translated, so the teachers
must be pooled in canonical identifiers rather than in visible ones. Let $\mathbf{a}_k$ be the multi-hot
encoding of $a_k$ over $\Omega(T)$. Averaging these encodings over the retained teachers and
thresholding the average gives the soft and the consensus anchor,
\begin{equation}\label{eq:abar}
\bar{\mathbf{a}}=\frac{1}{|\mathcal{S}^{+}|}\sum_{k\in\mathcal{S}^{+}}\mathbf{a}_k,
\qquad
a^{*}=\{i\in\Omega(T)\mid\bar{\mathbf{a}}_i\ge\tau\},
\end{equation}
where $\bar{\mathbf{a}}$ is the soft anchor, which records how strongly the teachers agree on each
identifier, and $a^{*}$ is the consensus anchor obtained at $\tau=1/2$. The soft version is what the student
is trained against, because agreement strength is itself a useful signal. The hard version is needed in the
next step, where a trace has to be rewritten around a definite set of cells.

\textbf{Reasoning Target.} The reasoning path does not transfer. A copied teacher trace would reference
cells that the receiving rendering has moved, injecting the positional confusion we are removing, so each
rendering needs a trace written for its own layout. We take as reference the favorable output with
the highest length-normalized answer likelihood, $k^{*}=\arg\max_{k\in\mathcal{S}^{+}}|y|^{-1}\log
p_{\theta_0}(y\mid x_k,q)$, and map the consensus anchor into each layout with $g_k^{*}=\mu_k^{-1}(a^{*})$. A teacher trace that already
follows $g_k^{*}$ is kept and only its anchor is replaced. For every other rendering the frozen model is
given $x_k$, the question, $c_{k^{*}}$, $g_k^{*}$ and the reference answer, and rewrites the table references
for its own layout. A rewritten output is accepted only if it passes three checks,
\begin{equation}\label{eq:accept}
\mathcal{V}=\big\{k\,\big|\,
\mathrm{Ref}(c_k^{*})\subseteq\mathcal{P}_k,\,
\mu_k(g_k^{*})=a^{*},\,
\operatorname{Match}(\hat{y}_k^{*},y)=1\big\},
\end{equation}
where $\mathrm{Ref}(\cdot)$ collects the rows and columns a trace mentions, $\mathcal{P}_k$ is the set of
rows and columns visible in $x_k$, $c_k^{*}$ and $\hat{y}_k^{*}$ are the trace and the answer of the kept or
rewritten output, and $\mathcal{V}$ is the set of renderings with a complete target. A trace must
cite only visible cells, ground on the consensus evidence, and reach the gold answer.

\subsection{Cross-Rendering Distillation}\label{sec:cons}
The student $p_{\theta}$ is initialized from $p_{\theta_0}$ and trained on those targets. A response has three
spans, so we place one objective on each, and its form follows the type of target it must match.

\textbf{Anchor.} The target is an unordered set of identifiers, so each identifier is an independent
yes-or-no decision and binary cross-entropy is the natural fit,
\begin{equation}\label{eq:anchor}
\mathcal{L}_{\mathrm{anchor}}^{k}=\mathrm{BCE}\big(\bar{\mathbf{a}},\,q_{\theta,k}\big),
\qquad
q_{\theta,k}(i)=p_{\theta,k}^{a}\big(\mu_k^{-1}(i)\big),
\end{equation}
where $p_{\theta,k}^{a}$ is the probability the student places on each row and column of its anchor span
under $x_k$, and $q_{\theta,k}$ carries that probability into canonical identifiers so that it can be
compared with $\bar{\mathbf{a}}$. Scoring both sides in a common coordinate system lets renderings
that show the same cell in different places be pulled toward one target in the original table.

\textbf{Answer.} The target is a distribution rather than a single label, because it averages several
teachers, so we pull the student toward it on that span with a KL term,
\begin{equation}\label{eq:answer}
\mathcal{L}_{\mathrm{answer}}^{k}=\mathrm{D}_{\mathrm{KL}}\big(\bar{\mathbf{y}}\,\Vert\,p_{\theta,k}^{y}\big),
\end{equation}
where $p_{\theta,k}^{y}$ is the student distribution over the answer span under teacher forcing on $y$. Both
sides read the same answer sequence, so they align position by position.

\textbf{Reasoning.} The target is one specific token sequence written for the rendering at hand, so we use
cross-entropy at the token level, computed over the reasoning span alone,
\begin{equation}\label{eq:reason}
\mathcal{L}_{\mathrm{reason}}^{k}=\mathrm{CE}\big(c_k^{*},\,p_{\theta,k}^{c}\big),
\end{equation}
where $p_{\theta,k}^{c}$ is the student distribution over the reasoning span under $x_k$. The anchor and answer
spans are excluded, so every rendering keeps a reasoning path of its own.

The three terms are averaged over the renderings that have a complete target, which gives the training
objective,
\begin{equation}\label{eq:loss}
\mathcal{L}=\frac{1}{|\mathcal{V}|}\sum_{k\in\mathcal{V}}
\Big(\lambda\mathcal{L}_{\mathrm{anchor}}^{k}
+\beta\mathcal{L}_{\mathrm{answer}}^{k}
+\mathcal{L}_{\mathrm{reason}}^{k}\Big),
\end{equation}
where $\lambda$ and $\beta$ weight the anchor and the answer terms against a reasoning term of weight one. Only the anchor and the answer are tied across renderings, which leaves every rendering free to
explain the table it was given. This closes the two questions left open in Sec.~\ref{sec:study}. The anchor
says what can be safely transferred, and dynamic teacher selection says who transfers it. At inference the
model reads one rendering and returns one response, while teacher selection, the twelve renderings and the
canonical maps all stay in training.

\begin{table*}[t]
\centering\small
\setlength{\tabcolsep}{3.3pt}
\begin{tabular}{l|l|cc|cc|cc|cc|cc}
\toprule
\multirow{2}{*}{\textbf{Backbone}} & \multirow{2}{*}{\textbf{Method}}
& \multicolumn{2}{c}{\textbf{HiTab}} & \multicolumn{2}{c}{\textbf{WikiTQ}}
& \multicolumn{2}{c}{\textbf{SQA}} & \multicolumn{2}{c}{\textbf{OpenWT}}
& \multicolumn{2}{c}{\textbf{Average}}\\
\cmidrule(lr){3-4}\cmidrule(lr){5-6}\cmidrule(lr){7-8}\cmidrule(lr){9-10}\cmidrule(lr){11-12}
 & & mean$\uparrow$ & flip$\downarrow$ & mean$\uparrow$ & flip$\downarrow$ & mean$\uparrow$ & flip$\downarrow$
 & mean$\uparrow$ & flip$\downarrow$ & mean$\uparrow$ & flip$\downarrow$\\
\midrule
\multirow{5}{*}{Qwen3-8B}
 & Base                                   & 66.8\sdv{0.58} & 57.1\sdv{0.82} & 70.1\sdv{0.31} & 53.3\sdv{0.46} & 57.3\sdv{0.46} & 69.3\sdv{0.59} & 75.8\sdv{0.22} & 39.3\sdv{0.31} & 67.5\sdv{0.21} & 54.8\sdv{0.31}\\
 & SeqKD                                  & 71.7\sdv{0.45} & 48.6\sdv{0.64} & 76.0\sdv{0.23} & 42.7\sdv{0.35} & 64.3\sdv{0.30} & 60.6\sdv{0.44} & 79.9\sdv{0.15} & 30.7\sdv{0.20} & 73.0\sdv{0.14} & 45.6\sdv{0.22}\\
 & SFT                                    & \sd{73.9}\sdv{0.38} & 43.6\sdv{0.44} & \bd{81.8}\sdv{0.20} & 40.3\sdv{0.26} & \sd{67.8}\sdv{0.27} & 56.7\sdv{0.39} & 82.1\sdv{0.13} & 28.3\sdv{0.20} & \sd{76.4}\sdv{0.12} & 42.2\sdv{0.17}\\
 & Multi-fmt KD                           & 72.6\sdv{0.28} & \sd{38.2}\sdv{0.43} & 79.5\sdv{0.17} & \sd{33.3}\sdv{0.21} & 66.7\sdv{0.24} & \sd{52.6}\sdv{0.31} & \sd{82.3}\sdv{0.12} & \bd{24.0}\sdv{0.17} & 75.3\sdv{0.12} & \sd{37.0}\sdv{0.17}\\
 & \textbf{\method (Ours)}                & \bd{75.5}\sdv{0.25} & \bd{33.3}\sdv{0.36} & \sd{81.7}\sdv{0.14} & \bd{27.9}\sdv{0.20} & \bd{70.7}\sdv{0.20} & \bd{47.2}\sdv{0.32} & \bd{85.9}\sdv{0.11} & \sd{24.1}\sdv{0.14} & \bd{78.4}\sdv{0.10} & \bd{33.1}\sdv{0.12}\\
\midrule
\multirow{5}{*}{Llama-3.1-8B}
 & Base                                   & 48.7\sdv{0.55} & 78.0\sdv{0.85} & 55.3\sdv{0.34} & 64.2\sdv{0.48} & 47.1\sdv{0.52} & 84.6\sdv{0.70} & 69.9\sdv{0.23} & 51.2\sdv{0.30} & 55.2\sdv{0.20} & 69.5\sdv{0.31}\\
 & SeqKD                                  & 58.1\sdv{0.44} & 64.3\sdv{0.70} & 63.3\sdv{0.28} & 54.9\sdv{0.40} & 57.9\sdv{0.37} & 71.9\sdv{0.49} & 73.1\sdv{0.18} & 41.5\sdv{0.23} & 63.1\sdv{0.16} & 58.1\sdv{0.26}\\
 & SFT                                    & \sd{68.5}\sdv{0.41} & 57.7\sdv{0.60} & 68.2\sdv{0.24} & 47.0\sdv{0.28} & 63.4\sdv{0.36} & 67.7\sdv{0.44} & \sd{76.3}\sdv{0.15} & 40.8\sdv{0.25} & \sd{69.1}\sdv{0.17} & 53.3\sdv{0.18}\\
 & Multi-fmt KD                           & 66.0\sdv{0.38} & \sd{49.3}\sdv{0.48} & \sd{69.6}\sdv{0.18} & \sd{40.3}\sdv{0.23} & \sd{63.5}\sdv{0.25} & \sd{60.3}\sdv{0.42} & 74.4\sdv{0.14} & \sd{37.0}\sdv{0.23} & 68.4\sdv{0.13} & \sd{46.7}\sdv{0.18}\\
 & \textbf{\method (Ours)}                & \bd{71.8}\sdv{0.33} & \bd{46.1}\sdv{0.42} & \bd{75.2}\sdv{0.15} & \bd{36.7}\sdv{0.24} & \bd{69.3}\sdv{0.22} & \bd{56.1}\sdv{0.34} & \bd{78.9}\sdv{0.12} & \bd{33.5}\sdv{0.18} & \bd{73.8}\sdv{0.12} & \bd{43.1}\sdv{0.14}\\
\midrule
\multirow{5}{*}{Gemma-2-9B}
 & Base                                   & 61.4\sdv{0.58} & 63.9\sdv{0.74} & 60.5\sdv{0.36} & 59.1\sdv{0.44} & 51.8\sdv{0.41} & 74.0\sdv{0.58} & 77.1\sdv{0.20} & 37.9\sdv{0.32} & 62.7\sdv{0.20} & 58.7\sdv{0.30}\\
 & SeqKD                                  & 66.5\sdv{0.41} & 52.9\sdv{0.56} & 70.1\sdv{0.26} & 47.7\sdv{0.32} & 60.5\sdv{0.37} & 63.9\sdv{0.52} & 80.7\sdv{0.15} & 32.0\sdv{0.23} & 69.5\sdv{0.16} & 49.1\sdv{0.19}\\
 & SFT                                    & \bd{72.1}\sdv{0.39} & 47.9\sdv{0.51} & 72.4\sdv{0.19} & 43.0\sdv{0.26} & \sd{67.3}\sdv{0.30} & 57.1\sdv{0.45} & 81.5\sdv{0.16} & 30.8\sdv{0.18} & \sd{73.3}\sdv{0.14} & 44.7\sdv{0.18}\\
 & Multi-fmt KD                           & 68.5\sdv{0.30} & \sd{39.4}\sdv{0.38} & \sd{73.5}\sdv{0.20} & \sd{35.9}\sdv{0.23} & 63.4\sdv{0.24} & \sd{56.3}\sdv{0.40} & \sd{82.1}\sdv{0.14} & \sd{28.3}\sdv{0.20} & 71.9\sdv{0.12} & \sd{40.0}\sdv{0.15}\\
 & \textbf{\method (Ours)}                & \sd{72.0}\sdv{0.27} & \bd{36.7}\sdv{0.40} & \bd{80.3}\sdv{0.14} & \bd{33.0}\sdv{0.22} & \bd{71.0}\sdv{0.20} & \bd{48.4}\sdv{0.28} & \bd{84.4}\sdv{0.11} & \bd{25.3}\sdv{0.16} & \bd{76.9}\sdv{0.09} & \bd{35.9}\sdv{0.16}\\
\midrule
\multirow{5}{*}{Ministral-8B}
 & Base                                   & 58.8\sdv{0.56} & 70.2\sdv{0.77} & 57.5\sdv{0.31} & 56.8\sdv{0.45} & 53.1\sdv{0.46} & 75.9\sdv{0.59} & 73.2\sdv{0.21} & 43.0\sdv{0.33} & 60.7\sdv{0.18} & 61.5\sdv{0.27}\\
 & SeqKD                                  & 63.4\sdv{0.42} & 58.1\sdv{0.65} & 69.3\sdv{0.24} & 48.6\sdv{0.38} & 62.4\sdv{0.37} & 65.1\sdv{0.53} & 78.1\sdv{0.15} & 34.4\sdv{0.22} & 68.3\sdv{0.15} & 51.6\sdv{0.27}\\
 & SFT                                    & 69.4\sdv{0.36} & 53.9\sdv{0.60} & \sd{76.2}\sdv{0.19} & 44.1\sdv{0.26} & \sd{63.9}\sdv{0.29} & 58.1\sdv{0.43} & \bd{82.0}\sdv{0.15} & 34.3\sdv{0.24} & \sd{72.9}\sdv{0.13} & 47.6\sdv{0.21}\\
 & Multi-fmt KD                           & \sd{69.8}\sdv{0.37} & \sd{46.5}\sdv{0.52} & 74.6\sdv{0.21} & \sd{38.3}\sdv{0.27} & 63.7\sdv{0.30} & \sd{54.5}\sdv{0.34} & 79.4\sdv{0.15} & \sd{31.0}\sdv{0.17} & 71.9\sdv{0.13} & \sd{42.6}\sdv{0.15}\\
 & \textbf{\method (Ours)}                & \bd{72.7}\sdv{0.26} & \bd{42.6}\sdv{0.41} & \bd{79.7}\sdv{0.16} & \bd{32.7}\sdv{0.23} & \bd{70.3}\sdv{0.23} & \bd{47.7}\sdv{0.31} & \sd{81.8}\sdv{0.11} & \bd{27.4}\sdv{0.14} & \bd{76.1}\sdv{0.10} & \bd{37.6}\sdv{0.14}\\
\bottomrule
\end{tabular}
\caption{
Main Results. \underline{mean $\uparrow$} is accuracy averaged over the twelve renderings and
\underline{flip $\downarrow$} the fraction of questions answered differently under them. Best is bold,
second-best \underline{underlined}; subscripts are standard deviations over three inference passes.}
\label{tab:main}
\end{table*}

\section{Experiments}
In this section we evaluate the effectiveness of \method. We first introduce the experimental setup
(Sec.~\ref{sec:setup}). We then organize our experiments around four key research questions.
\textbf{Q1}: Does \method improve accuracy and reduce the gap across renderings (Sec.~\ref{sec:main})?
\textbf{Q2}: Does every component contribute, and do its
self-generated targets carry the gain (Sec.~\ref{sec:abl})? \textbf{Q3}: Does \method generalize to unseen
renderings (Sec.~\ref{sec:sens})? \textbf{Q4}: What is the position of \method in practice
(Sec.~\ref{sec:disc})?

\subsection{Experimental Setup}\label{sec:setup}
\paragraph{Models and configurations.}
We evaluate four instruction-tuned backbones, Qwen3-8B~\citep{qwen3}, Llama-3.1-8B~\citep{grattafiori2024llama3},
Gemma-2-9B~\citep{gemmateam2024gemma2} and Ministral-8B~\citep{mistral2024ministraux}. Every trained method is fully
fine-tuned for two epochs with $\lambda{=}\beta{=}0.3$, under one recipe shared by all backbones and
benchmarks, so nothing is tuned per setting.

\paragraph{Benchmarks.}
We use four table question answering benchmarks, HiTab~\citep{cheng2022hitab}, WikiTQ~\citep{pasupat2015wtq},
SQA~\citep{iyyer2017search} and Open-WikiTable~\citep{kweon2023open}. For every question we build the twelve
renderings of Sec.~\ref{sec:prelim}, which leave the question, the gold answer and the meaning of the table
unchanged. 

\paragraph{Baselines.}
We compare \method against four baselines: (1) \textbf{Base}, the untrained backbone; (2) \textbf{SeqKD}, which
distills every rendering onto its own output; (3) \textbf{SFT}, which fine-tunes on the gold answers with no
cross-rendering supervision; and (4) \textbf{Multi-format KD}, which ties the answers of two renderings without
grounding them in the table.

\paragraph{Metrics.}
We report two numbers. \underline{\emph{Mean}} is accuracy averaged over the twelve renderings, and
\underline{\emph{flip}} is the fraction of questions that do not receive the same answer under all twelve
renderings. Each model is trained once and then decoded three times; flip is computed inside a pass, over the twelve
renderings of that pass, and every entry is the mean over the three passes with the standard deviation as a
subscript. All methods are scored on the same set of questions and with the same number-aware answer matcher, which
resolves numbers, units and multi-cell answers.

\subsection{Main Results (Q1)}\label{sec:main}

Table~\ref{tab:main} compares \method with the baselines on four backbones and four benchmarks, and
Fig.~\ref{fig:render} opens each backbone's average into its twelve renderings. \method improves both
metrics on every backbone and leads every distillation baseline on both. Before training the twelve renderings
swing widely on every backbone; under \method the same profiles are almost flat and sit far higher, and the
gain is largest on the backbones that swing the most. On every backbone average \method gains $2.0$ to $4.7$
points of mean and $3.6$ to $5.0$ of flip over the strongest baseline, against standard deviations of at most
$0.3$ in that column. Four of the thirty-two per-benchmark cells sit within one standard deviation of the best baseline, and none
of them changes which method leads on either of the two averages, or the size of that lead.

\subsection{Ablation Study (Q2)}\label{sec:abl}
Table~\ref{tab:abl} removes one component of \method at a time on Qwen3-8B, on HiTab and Open-WikiTable.
Every component contributes, and they contribute in different directions. Removing the anchor alignment costs
the most consistency and the least accuracy on both benchmarks, removing the reasoning supervision costs the
most accuracy, and replacing the per-sample teacher set with a single fixed rendering costs both metrics at
once, on both benchmarks.

An ablation removes a component; Table~\ref{tab:repl} keeps every component and replaces what a target
contains. A random anchor of the same size costs $3.6$ points of mean on HiTab and $3.0$ on
Open-WikiTable, more than removing the anchor term altogether, so what the anchor names matters and not only
its pressure to be consistent. Copying the reference trace instead of rewriting it for each layout costs
$3.1$ and $3.8$ points of mean and $4.5$ and $2.8$ of flip.

\subsection{Generalization to Unseen Renderings (Q3)}\label{sec:sens}

\begin{figure*}[t]
\centering
\begin{minipage}[t]{0.473\textwidth}
\centering
\includegraphics[width=0.495\linewidth]{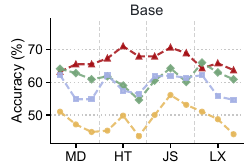}\hfill
\includegraphics[width=0.495\linewidth]{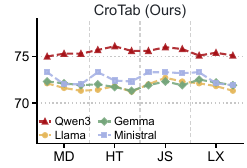}
\caption{
Per-Rendering Profile on HiTab. Each line is one backbone across the twelve renderings, grouped by format.}
\label{fig:render}
\end{minipage}\hfill
\begin{minipage}[t]{0.473\textwidth}
\centering
\includegraphics[width=0.495\linewidth]{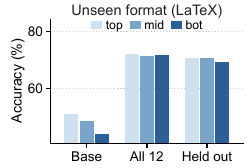}\hfill
\includegraphics[width=0.495\linewidth]{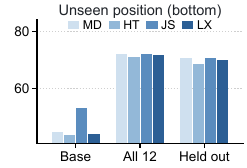}
\caption{
Leave-One-Axis-Out Generalization on Llama-3.1-8B. Each model is scored on the cells it never saw.}
\label{fig:gen}
\end{minipage}
\end{figure*}

We remove one whole axis of the grid at a time: dropping every LaTeX rendering leaves three formats, and
dropping every bottom placement leaves two positions. Fig.~\ref{fig:gen} scores each model on exactly the
cells it never saw, on Llama-3.1-8B. Holding out an entire axis costs a couple of points. The held-out models
stay within three points of the model trained on all twelve renderings and remain far above Base on every
cell, on the unseen format and on the unseen position alike.

\begin{table*}[t]
\centering\small
\begin{minipage}[t]{0.473\textwidth}
\centering\small
\setlength{\tabcolsep}{2.0pt}
\begin{tabular}{l|cc|cc}
\toprule
\multirow{2}{*}{\textbf{Variant}} & \multicolumn{2}{c}{\textbf{HiTab}}
& \multicolumn{2}{c}{\textbf{OpenWT}}\\
\cmidrule(lr){2-3}\cmidrule(lr){4-5}
 & mean$\uparrow$ & flip$\downarrow$ & mean$\uparrow$ & flip$\downarrow$\\
\midrule
\textbf{\method (full)}                          & \bd{75.5}\sdv{0.25} & \bd{33.3}\sdv{0.36} & \bd{85.9}\sdv{0.11} & \bd{24.1}\sdv{0.14}\\
\quad \emph{w/o} anchor alignment       & \sd{74.0}\sdv{0.35} & 40.2\sdv{0.50} & \sd{84.1}\sdv{0.13} & 26.3\sdv{0.19}\\
\quad \emph{w/o} answer alignment       & 73.5\sdv{0.33} & 38.5\sdv{0.42} & 83.7\sdv{0.12} & \sd{24.9}\sdv{0.17}\\
\quad \emph{w/o} reasoning supervision  & 71.2\sdv{0.28} & \sd{37.1}\sdv{0.42} & 80.5\sdv{0.12} & 25.8\sdv{0.18}\\
\quad \emph{w/o} dynamic teacher        & 72.9\sdv{0.30} & 38.0\sdv{0.45} & 81.9\sdv{0.11} & 26.2\sdv{0.16}\\
\bottomrule
\end{tabular}
\caption{
Component Ablation on Qwen3-8B. Best is bold, second-best \underline{underlined};
subscripts are standard deviations.}
\label{tab:abl}
\end{minipage}\hfill
\begin{minipage}[t]{0.473\textwidth}
\centering\small
\setlength{\tabcolsep}{2.0pt}
\begin{tabular}{l|cc|cc}
\toprule
\multirow{2}{*}{\textbf{Training target}} & \multicolumn{2}{c}{\textbf{HiTab}}
& \multicolumn{2}{c}{\textbf{OpenWT}}\\
\cmidrule(lr){2-3}\cmidrule(lr){4-5}
 & mean$\uparrow$ & flip$\downarrow$ & mean$\uparrow$ & flip$\downarrow$\\
\midrule
\textbf{\method (full)}              & \bd{75.5}\sdv{0.25} & \bd{33.3}\sdv{0.36} & \bd{85.9}\sdv{0.11} & \bd{24.1}\sdv{0.14}\\
\quad anchor $\rightarrow$ removed   & \sd{74.0}\sdv{0.35} & 40.2\sdv{0.50} & \sd{84.1}\sdv{0.13} & 26.3\sdv{0.19}\\
\quad anchor $\rightarrow$ random    & 71.9\sdv{0.34} & \sd{37.4}\sdv{0.48} & 82.9\sdv{0.14} & \sd{25.6}\sdv{0.18}\\
\quad reasoning $\rightarrow$ copied & 72.4\sdv{0.28} & 37.8\sdv{0.39} & 82.1\sdv{0.14} & 26.9\sdv{0.17}\\
\bottomrule
\end{tabular}
\caption{
Target Replacement on Qwen3-8B. Every component is kept and only what a target contains is replaced.}
\label{tab:repl}
\end{minipage}
\end{table*}

\subsection{Position of \method (Q4)}\label{sec:disc}
\method is designed to make one model reliable across every way a table can be written, rather than to make a
model that is good at one preferred way. That design pays off twice. It is cheap to run: the twelve renderings,
the per-sample teachers and the canonical maps all belong to training, the targets come from the model itself
rather than from a larger teacher, and at inference the model reads one rendering and runs once, so serving
costs what any model of its size costs. Voting over renderings at test time buys similar stability but pays for
it on every query, which puts \method within reach of resource-constrained deployments that cannot afford an
ensemble. It also fits how tables actually reach a system: a database returns JSON, a web page returns HTML, a
document returns Markdown, and rows arrive in whatever order the source used. Converting all of this to one
format is often lossy, and the component that serializes the table is usually not the one being deployed, so a
deployer needs no fixed input format and no per-source tuning to serve users whose tables come from many different upstream systems and formats.

\section{Related Work}
\paragraph{Table Rendering in Table Reasoning.}
Early table reasoning relied on specialized encoders~\citep{herzig2020tapas,liu2022tapex}, while recent systems
prompt or fine-tune general LLMs~\citep{cheng2023binder,li2023tablegpt,cao2025tablemaster}, synthesize structured query data and improve
efficiency and robustness via denoising, table pruning, and stepwise model
routing~\citep{guo2025sqlforge,ye2026tableqa,guo2026rethinking,ye2026rethinking}, and the
latest of them optimize table reasoning directly with reinforcement learning over verifiable
answers~\citep{yang2025tabler1,lei2025reasoningtable}. Either way the table has to be
serialized first, and a growing body of work shows that the choice of serialization changes what the model
answers. Table Meets LLM~\citep{sui2024table}, TAP4LLM~\citep{sui2024tap4llm} and
TabVerse~\citep{tabverse2026} probe this systematically, and other studies report the same sensitivity to
format and to where the evidence sits~\citep{deng2024tables,liu2024rethinking,liu2024lost}. These are
benchmarks and analyses, so they measure the bias rather than remove it. The methods that do act on it either pick a
favorable format, transfer from one fixed position, apply cross-format distillation for knowledge conflicts, or replace plain linearization with graph-based representations or structure-aware encoders~\citep{zhang2024flextaf,torr2025,wang2025pos2distill,yu2026format,wang2026beyond,li2025tamo}; related structure-aware designs also exploit layout, graph, and compact structured encodings across documents, code, and relational data~\citep{li2026structure,tang2025slidecoder,tang2026efficientpostergen,chen2026electhinker,liu2026benchmarking,tang2026codeshrink,DBLP:conf/kdd/GuoHCZWZCL26,you2026drdgrl,zhu2026tmte,zhu2026rhea,zhu2026effectivefederatedmultimodalgraph,zhu2026towards,xiao2023user}. \method instead treats format and position as one structural bias and removes it inside the model, so the
input format and the decoding procedure both stay unchanged.

\paragraph{Self-Distillation.}
Knowledge distillation normally moves behavior from a larger teacher into a smaller
student~\citep{hinton2015distilling,gou2021kdsurvey}, and sequence-level variants distil whole
generations~\citep{kim2016seqkd}. Self-distillation drops the external teacher and lets a model supervise
itself with its own correct outputs, as in self-taught reasoning~\citep{zelikman2022star} and rationale-based
distillation~\citep{hsieh2023distilling}, while self-consistency exploits the same redundancy at test time
rather than in training~\citep{wang2023selfconsistency}. Recent extensions further explore on-policy distillation, self-evolution, collaborative rollout sharing, and teacher-free or demonstration-driven transfer~\citep{li2026teacher,guo2026searchawareonpolicyselfdistillationsibling,xu2026dart,yu2026stabilizing,zhang2026heterogeneous,huang2026tacd,huang2026learning,huang2026zerovln}. All of them transfer a whole response or policy. \method asks
which part of a response survives rendering changes and aligns only that part.

\paragraph{LLM Reasoning and Post-Training.}
Beyond table-specific serialization, recent work improves foundation-model reasoning through better supervision and calibration, including controlling reasoning length~\citep{huang2026does}, stepwise or rubric-guided reward signals~\citep{yue2026promotingefficientreasoning,ye2026rubric,huang2026deferred,li2026revisitingnecessityserialrubric}, and adaptive scheduling, calibration, and framing-robust alignment~\citep{huang2025adaptive,Huang2026RealTimeAR,liu-etal-2026-neurosym,liu2026harmfulcontentenoughcontinuation}. Complementary efficiency and reliability studies investigate context allocation, KV-cache compression and reuse, rate-distortion limits, and security-aware code reasoning~\citep{liu2026lawscontextallocationcausal,wu2026taskaware,wu-etal-2026-centralkv,wen2026speccache,xi-etal-2026-cost,chen2026hardsecbench,tang2026vultriage,tang2026dcvd}. Another line strengthens multi-step tool-use and search-augmented reasoning through reinforcement learning, synthetic trajectories, environment scaling, memory and reliability safeguards, and agentic evaluation benchmarks~\citep{chai2025rlfactory,guo2026stateactionoodatoolreliable,chen-etal-2026-toolforge,he2026workrover,wu2026promsa,chen2026learning,xu2026beyond,chen2026false,liu2026convergent,zhang2026memmark,zhang2026consensus,huang2026guiagents,he2026localsearchbench,he2026vistahop,wu2026vissearch,su2026sellmore}.

\paragraph{Robustness Across Surface and Structural Variations.}
Sensitivity to surface form and input perturbations is a broader challenge across foundation models. Prior studies examine perceptual constancy, hallucination mitigation, and robustness to misleading inputs or domain shifts~\citep{sun2025probingperceptualconstancylarge,lyu2025revealing,lyu2026towards,lyu2026revealing,chen2026mvibench,chen2025r2ibench,Xia_2025_ICCV,huang2026progressive}, as well as compact cross-view representation alignment and token or frame selection under high-dimensional visual and geometric inputs~\citep{zhang2026gstep,zhu2026visa,li2024egoexofitness,xu2024llm,lyu2025towards,luo2026rethinking,luo2026compose,liu2026resstreamgs,na2025rep,li2025ntire}. Related efforts target normal-behavior modeling, anomaly localization, and execution-grounded generalization across changing environments~\citep{huang2025modeling,xiao2024make,zou2026homeguardian,xiao2024themis,huang2026choreoplan,lin2026fungraspzerofieldconditionedgraphattention}. \method resolves the table-reasoning counterpart of cross-rendering inconsistency within a single model at inference.

\section{Conclusion}
We study how the way a table is written affects LLM reasoning. A model answers the same question differently
when only the serialization or the row order changes, and the gap between oracle and realized accuracy shows
that the ability is suppressed rather than missing. Our analysis identifies what survives a change of
rendering: the answer and the evidence cells are shared, while the reasoning path is not, and the renderings
that answer a sample correctly vary from sample to sample. We therefore propose \method, which keeps the
correct renderings of each sample as teachers, merges their answers and evidence cells into one target on the
original table, and rewrites the reasoning for each layout. On four benchmarks and four backbones, \method
improves accuracy and cross-rendering consistency at the same time.

\begingroup
\hyphenpenalty=10000
\exhyphenpenalty=10000
\emergencystretch=3em
\bibliography{references}
\endgroup

\end{document}